\documentclass{article}

\PassOptionsToPackage{square}{natbib}
\usepackage[sglblindworkshop,final]{neurips_2026}
\workshoptitle{VLM4RWD}

\usepackage[utf8]{inputenc} 
\usepackage[T1]{fontenc}    
\usepackage{hyperref}       
\usepackage{url}            
\usepackage{booktabs}       
\usepackage{amsfonts}       
\usepackage{nicefrac}       
\usepackage{microtype}      
\usepackage{xcolor}         
\usepackage{amsmath}
\usepackage{tikz}
\usetikzlibrary{positioning,arrows.meta,calc,shapes.geometric}

\title{A VLM and SAM 3 Pipeline for the\\VistaQA Zero-Shot Grounding Challenge}

\author{%
  Beomjin Ahn \\
  Samsung Research \\
  Seoul, Korea \\
  \texttt{beomjin.ahn@samsung.com}
}

\begin{document}

\maketitle

\begin{abstract}
VistaQA asks a vision-language system to answer a free-form question and to segment the pixels that support the answer. Its GROVE metric takes the per-sample geometric mean of answer correctness and mask quality, so that neither can compensate for the other~\citep{azadani2026vistaqa}. We describe our system submitted to the VistaQA Zero-Shot Grounding Challenge at the VLM4RWD workshop. A single reasoning call to Gemini 4 Argon checks the question's premise, answers, and boxes the evidence its answer refers to. SAM~3~\citep{carion2026sam3} turns the boxes into instance masks, and a failed premise returns an empty mask set. On the 1,157 VistaQA samples the system reaches a GROVE score of 80.61 at $\varepsilon=0.1$, against 45.53 for the strongest published baseline, and leads at all three floors used by the benchmark.
\end{abstract}

\section{Introduction}

A vision-language model deployed to answer questions about images should also show where its answer comes from, so that a user can check it. Scoring the answer alone misses a model that answers correctly but points to the wrong pixels, and scoring masks alone misses the reverse. VistaQA scores both at once. Every sample asks for a free-form answer together with instance masks of the visual evidence, and GROVE combines the two per sample~\citep{azadani2026vistaqa}. More than a quarter of the samples ask about something that is not in the image, where the correct output states the absence and returns no mask.

In the published results, the evidence is the bottleneck. The strongest MLLM + SAM~3 pipelines answer 53--62\% of the questions correctly, but their mask scores stay between 35 and 42 (Table~\ref{tab:main}). Our system is therefore built around the evidence. One reasoning call to Gemini 4 Argon checks the question's premise, answers, and boxes each instance of the evidence, and SAM~3 turns the boxes into instance masks~\citep{carion2026sam3}. The premise check turns absent targets into abstentions, and the boxes leave the instance count and the localization to the answering model. The system reaches 80.61 GROVE at $\varepsilon=0.1$.

\section{Task and Metric}

VistaQA contains 1,157 expert-curated samples over six task types and six visual domains, from indoor and driving scenes to robotics, science and math. Of these, 314 are hallucination-aware samples whose target is absent or whose question cannot be answered from the image~\citep{azadani2026vistaqa}. For sample $i$, an LLM judge assigns a binary answer score $S_{a,i}$. The mask score $S_{m,i}$ matches predicted and ground-truth instance masks one to one and sums their IoU over the larger of the two instance counts. It is 1 when both sets are empty and 0 when exactly one is. GROVE averages the floored geometric mean
\begin{equation}
\mathrm{GROVE} = \frac{1}{N}\sum_{i=1}^{N}\sqrt{\max(S_{a,i},\varepsilon)\,\max(S_{m,i},\varepsilon)},
\end{equation}
with $\varepsilon\in\{0.01,0.05,0.1\}$ as in the VistaQA paper.

Three properties of the metric shape the system. A wrong answer caps a sample at $\sqrt{\varepsilon}$ however good its masks are. A hallucination-aware sample scores 1 only when the answer states the absence and no mask is returned. Every extra predicted instance enlarges the denominator, so the number of masks matters as much as their boundaries.

\section{System}

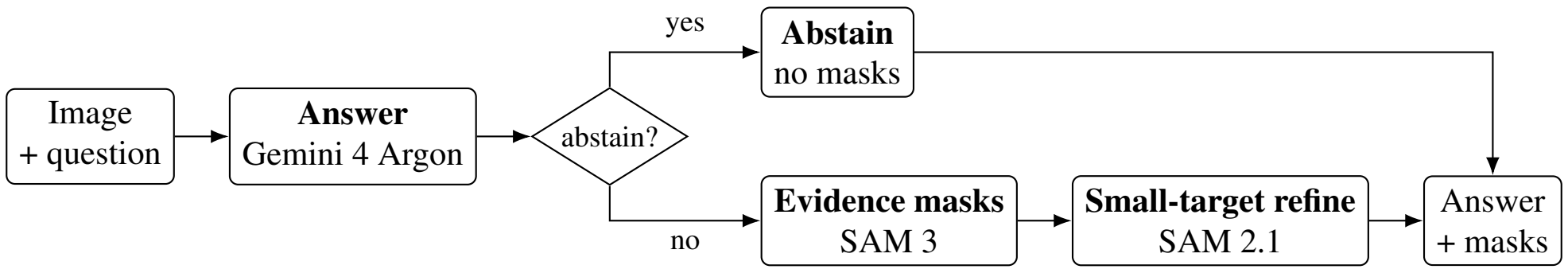
\begin{figure}[t]
\centering
\begin{tikzpicture}[
  font=\footnotesize,
  >={Latex[length=1.5mm]},
  box/.style={draw, rounded corners=2pt, align=center, inner sep=3pt},
  node distance=4.5mm,
]
\node[box] (in) {Image\\+ question};
\node[box, right=of in] (ans) {\textbf{Answer}\\Gemini 4 Argon};
\node[draw, diamond, aspect=1.6, inner sep=1.2pt, font=\scriptsize, right=of ans] (dec) {abstain?};
\node[box, anchor=west] (ev) at ($(dec.east)+(6mm,-7mm)$) {\textbf{Evidence masks}\\SAM~3};
\node[box, right=of ev] (ref) {\textbf{Small-target refine}\\SAM 2.1};
\node[box, anchor=west] (abs) at ($(dec.east)+(6mm,7mm)$) {\textbf{Abstain}\\no masks};
\node[box, right=of ref] (out) {Answer\\+ masks};
\draw[->] (in) -- (ans);
\draw[->] (ans) -- (dec);
\draw[->] (dec.north) |- node[pos=0.75, above, font=\scriptsize] {yes} (abs.west);
\draw[->] (dec.south) |- node[pos=0.75, below, font=\scriptsize] {no} (ev.west);
\draw[->] (ev) -- (ref);
\draw[->] (ref) -- (out);
\draw[->] (abs.east) -| (out.north);
\end{tikzpicture}
\caption{Pipeline. One answer call checks the premise, answers and boxes the evidence; a counting answer is settled by a vote over three samples. A failed premise or a zero count ends in an abstention. Otherwise SAM~3 turns the boxes into instance masks, and the masks of targets covering at most 3\% of the image are refined by a pixel vote with SAM 2.1.}
\label{fig:pipeline}
\end{figure}

Figure~\ref{fig:pipeline} shows the pipeline. Its input is the image and the question. The answer calls go to OpenRouter, and SAM~3 and SAM 2.1 run locally in float32 on a 4-core CPU.

\subsection{Answer}
\label{sec:answer}

A single call to Gemini 4 Argon (high reasoning effort, temperature 0) works in three steps and replies in JSON. It first checks the premise, verifying in the image every object, attribute, text and relation the question takes for granted. If the premise holds, it answers in one sentence. It then boxes the evidence under one rule. Evidence is what the answer refers to. For a reading, it is the smallest whole surface the text is written on, and objects mentioned only to locate the referent are context. Each box carries a noun-phrase label and a flag for regions of written characters.

Among the frontier MLLMs we tried during development, including Claude Fable 5.1 and GPT-6.1 Sol, Gemini 4 Argon gave the best results. The Gemini family is also trained to return object bounding boxes in a documented format, $[y_{\min}, x_{\min}, y_{\max}, x_{\max}]$ on a 0--1000 scale\footnote{\url{https://aistudio.google.com/docs/image-understanding}}, which the evidence boxes use directly. Counting answers are settled by self-consistency~\citep{wang2023selfconsistency}. Two further samples are drawn at temperature 1.0, the most frequent count among the three replies wins, and a tie keeps the first reply.

\subsection{Abstention}

When the premise check fails, the system answers ``There is no \emph{X} in the image'' with the absent noun phrase named by the model, and returns no masks. A count of zero also returns no masks, but keeps the model's own sentence when the premise holds.

\subsection{Evidence Masks}

SAM~3 segments each evidence box with a box prompt. The box label is also run as a SAM~3 concept prompt, and a concept instance that matches the box replaces the box mask. For a count, boxes and concept instances are matched one to one, so that each counted box yields exactly one mask. A box marked as written characters is used as the mask itself, since a line of text has no object boundary to trace.

\subsection{Small-Target Refinement}

The indoor and outdoor images of VistaQA come from SA-1B, which contains many small objects~\citep{azadani2026vistaqa}. The masks of small targets are therefore checked against a second segmenter. For a target whose box covers at most 3\% of the image, the mask becomes the pixel majority of three candidates. These are the SAM~3 mask, a SAM 2.1-tiny mask on the full image, and a SAM 2.1-tiny mask on a crop three times the box per side, where the target appears about twice as large. When the tiny model is unsure or the candidates disagree, SAM 2.1-large supplies the candidates, with the default quality thresholds of SAM 2's automatic mask generator~\citep{ravi2025sam2}.

\section{Zero-Shot Compliance and External Resources}

No component is trained or fine-tuned, and VistaQA is used only for the final evaluation. The answer prompt, including its evidence rule (Section~\ref{sec:answer}), is designed from the task definition and examples of the VistaQA paper~\citep{azadani2026vistaqa}. Development used a proxy set of 400 questions modeled on the description of VistaQA in that paper, with the same six task types and six domains and 108 questions that call for an abstention. Its images come from LVIS~\citep{gupta2019lvis} on COCO 2017~\citep{lin2014coco}, TextOCR~\citep{singh2021textocr}, nuImages~\citep{caesar2020nuscenes}, the YCB-Video, HOPE~\citep{tyree2022hope} and IC-BIN sets of BOP~\citep{hodan2018bop} and AI2D~\citep{kembhavi2016ai2d}, and the math questions use figures we rendered ourselves. The external components are Gemini 4 Argon through OpenRouter (Google Vertex only) and the open weights of SAM~3 and SAM 2.1, run locally. The answer calls for all 1,157 samples cost USD 27.79.

\begin{table}[t]
\caption{GROVE ($\times 100$) on VistaQA at the three floors, answer accuracy $\mathcal{T}$, mask score $\mathcal{M}$, and GROVE at $\varepsilon=0.1$ by task type. Baseline rows are the published VistaQA results for MLLM~+~SAM~3 pipelines~\citep{azadani2026vistaqa}; -T marks the thinking mode of GPT-5.4 and -I the instruct variant of Qwen3-VL~\citep{bai2025qwen3vl}.}
\label{tab:main}
\centering
\footnotesize
\setlength{\tabcolsep}{2.6pt}
\begin{tabular}{lccccc@{\quad}cccccc}
\toprule
 & \multicolumn{3}{c}{GROVE} & & & \multicolumn{6}{c}{GROVE$_{\varepsilon=0.1}$ by task} \\
\cmidrule(lr){2-4} \cmidrule(l){7-12}
System & $\varepsilon$=0.01 & 0.05 & 0.1 & $\mathcal{T}$ & $\mathcal{M}$ & Ident. & Attr. & OCR & Spat. & Count. & Comp. \\
\midrule
GPT-5.4-T + SAM~3 & 35.86 & 41.08 & 45.53 & 61.02 & 41.98 & 53.62 & 44.73 & 44.16 & 38.86 & 52.21 & 38.93 \\
Qwen3-VL-4B-I + SAM~3 & 34.14 & 38.98 & 43.30 & 53.15 & 39.91 & 50.36 & 47.46 & 40.96 & 36.32 & 45.52 & 38.43 \\
Qwen3-VL-32B-I + SAM~3 & 33.51 & 38.40 & 42.72 & 57.65 & 36.02 & 48.41 & 46.37 & 42.14 & 35.91 & 45.72 & 37.41 \\
GPT-5.4 + SAM~3 & 31.61 & 36.90 & 41.50 & 53.50 & 39.26 & 48.22 & 40.43 & 41.33 & 35.62 & 47.06 & 35.86 \\
Gemini 3 Flash + SAM~3 & 25.49 & 33.30 & 39.63 & 62.32 & 34.99 & 43.10 & 40.11 & 42.55 & 33.53 & 42.81 & 35.84 \\
\midrule
\textbf{Ours} & \textbf{77.52} & \textbf{79.21} & \textbf{80.61} & \textbf{83.75} & \textbf{81.54} & \textbf{79.85} & \textbf{83.31} & \textbf{79.65} & \textbf{76.47} & \textbf{80.96} & \textbf{83.61} \\
\bottomrule
\end{tabular}
\end{table}

\begin{table}[t]
\caption{GROVE ($\times 100$, $\varepsilon = 0.1$) by visual domain and on the non-hallucination (Non-H.) and hallucination-aware (Hall.) subsets. Baselines as in Table~\ref{tab:main}.}
\label{tab:domain}
\centering
\small
\setlength{\tabcolsep}{3.5pt}
\begin{tabular}{lcccccccc}
\toprule
System & Indoor & Outdoor & Math & AV & Robot. & Science & Non-H. & Hall. \\
\midrule
GPT-5.4-T + SAM~3 & 45.39 & 45.92 & 41.51 & 53.18 & 47.01 & 39.24 & 44.65 & 47.89 \\
Qwen3-VL-4B-I + SAM~3 & 43.64 & 46.84 & 27.37 & 59.39 & 41.78 & 36.80 & 36.81 & 60.72 \\
Qwen3-VL-32B-I + SAM~3 & 44.27 & 47.63 & 23.23 & 58.40 & 40.09 & 37.85 & 37.63 & 56.41 \\
GPT-5.4 + SAM~3 & 42.06 & 46.05 & 28.99 & 53.43 & 39.87 & 35.54 & 43.28 & 36.72 \\
Gemini 3 Flash + SAM~3 & 39.37 & 39.40 & 31.40 & 48.42 & 37.15 & 39.87 & 33.48 & 56.14 \\
\midrule
\textbf{Ours} & \textbf{83.64} & \textbf{81.50} & \textbf{75.90} & \textbf{83.86} & \textbf{69.61} & \textbf{87.76} & \textbf{76.97} & \textbf{90.41} \\
\bottomrule
\end{tabular}
\end{table}

\section{Results}

Table~\ref{tab:main} compares the system with the published MLLM + SAM~3 pipelines, the strongest systems in the VistaQA paper. It scores 80.61 at $\varepsilon=0.1$, 35.08 above the best baseline, and leads at all three floors. Both components improve, and the mask score gains the most, from 41.98 to 81.54. The margin holds on every task type and every domain (Table~\ref{tab:domain}). Spatial questions remain the hardest task type, as for the baselines, and robotics is our weakest domain. On the hallucination-aware subset the system returns no mask on 297 of the 314 samples. The baselines were scored before the v1.1 annotation corrections.

\section{Conclusion}

One reasoning call that decides on abstention, answer and evidence boxes, followed by SAM~3 on the boxes, nearly doubles the mask score of the published pipelines on VistaQA. Spatial questions and the robotics domain remain the weakest parts of the system. The same structure suits deployments that need verifiable answers. A general-purpose model decides what the answer refers to, a dedicated segmenter draws it, and a premise check lets the system decline when the target is not there. Every answer thus comes with evidence a user can check, which is a step toward VLMs whose outputs can be trusted in real-world use.

\section*{Reproducibility}

Code, predictions in the official format and the evaluation outputs used for verification are available at \url{https://github.com/beomjin-ahn/VistaQA-Zero-Shot-Challenge}. Scores are computed with the official VistaQA evaluation code\footnote{\url{https://github.com/VistaQA/VistaQA-Evaluation}} and Qwen2.5-14B-Instruct as the answer judge, as in the VistaQA paper.

\bibliographystyle{plainnat}
\bibliography{references}

\end{document}